\documentclass[11pt,a4paper]{article}

\usepackage[utf8]{inputenc}
\usepackage[T1]{fontenc}
\usepackage{lmodern}
\usepackage[margin=1in]{geometry}
\usepackage{amsmath,amssymb,amsthm,mathtools}
\usepackage{algorithm}
\usepackage{algpseudocode}
\usepackage{booktabs}
\usepackage{multirow}
\usepackage{graphicx}
\usepackage{xcolor}
\usepackage{microtype}
\usepackage[numbers,sort&compress]{natbib}
\usepackage[colorlinks=true,linkcolor=blue!60!black,citecolor=teal!70!black,urlcolor=blue!60!black]{hyperref}
\newcommand{\doi}[1]{doi:\,\href{https://doi.org/#1}{\nolinkurl{#1}}}

\newcommand{\firstauthor}{Shang-Chih Lin}
\newcommand{\firstauthoremail}{p48124045@gs.ncku.edu.tw}
\newcommand{\secondauthor}{Ray-Bing Chen}
\newcommand{\secondauthoremail}{rbchen@stat.nthu.edu.tw}
\newcommand{\corrauthor}{Chih-Yung Wu}
\newcommand{\corrauthoremail}{cywu@gs.ncku.edu.tw}

\newtheorem{proposition}{Proposition}

\title{\textbf{Q-MORBO-Mix: A Hybrid Quantum-Classical, GPU-Accelerated Framework for High-Dimensional, Low-Data, Mixed-Variable Multi-Objective Bayesian Optimization}}

\author{%
  \firstauthor$^{1}$,\quad
  \secondauthor$^{2}$,\quad
  \corrauthor$^{1,*}$\\[6pt]
  \footnotesize $^{1}$Department of Aeronautics and Astronautics, National Cheng Kung University, Tainan, Taiwan\\
  \footnotesize $^{2}$Institute of Statistics and Data Science, National Tsing Hua University, Hsinchu, Taiwan\\
  \footnotesize Emails: \texttt{\firstauthoremail}, \texttt{\secondauthoremail}, \texttt{\corrauthoremail}\\
  \footnotesize $^{*}$Corresponding author
}

\date{December 16, 2026}

\begin{document}

\maketitle

\begin{abstract}
Expensive multiphysics simulations in aerospace propulsion, turbomachinery blade design, and statistical design of computer experiments routinely require optimizing heterogeneous decision spaces combining continuous geometric coordinates, ordinal integer counts, unordered categorical material or topology choices, and binary architectural switches under multiple conflicting objectives and severe evaluation budgets ($N = 10\text{--}100$) across dimensionalities $D = 2\text{--}200+$. Existing Bayesian optimization (BO) and quantum-inspired quadratic unconstrained binary optimization (QUBO) approaches break down when all six engineering demands coexist: standard automatic relevance determination Gaussian processes (ARD-GPs) suffer from distance concentration and hyperparameter overfitting in high-dimensional low-data regimes; binary-expanding continuous coordinates into QUBO induces bit explosion and destroys exact gradients; statevector quantum approximate optimization algorithm (QAOA) simulators encounter an $O(2^n)$ memory wall while underperforming exact enumeration at low bit widths; and linear scalarization omits non-convex Pareto fronts. We introduce \textbf{Q-MORBO-Mix}, a unified PyTorch CUDA framework that resolves all four structural contradictions without heavy external dependencies. Q-MORBO-Mix integrates: (i) a first-class four-type variable space paired with a Mercer-PSD additive--multiplicative mixed kernel under dimension-scaled LogNormal lengthscale priors (\texttt{DSP-MixedGP}) and an automatic low-rank Bayesian Factorization Machine (\texttt{BFM-QUBO}) branch for high-dimensional discrete domains ($D_{\mathrm{disc}} \ge 100$); (ii) parallel dual-space (Euclidean + Hamming) multi-objective trust regions; (iii) a two-stage decoupled acquisition pipeline combining normalized Augmented Tchebycheff batch QUBO solving, GPU projected Adam continuous refinement over smooth log-sum-exp Augmented Tchebycheff UCB, offline feasibility repair, and exact \texttt{qLogNEHVI}/\texttt{qLogNParEGO} screening with Phase-I feasibility recovery; and (iv) an anti-gimmick heterogeneous \texttt{ComputeRouter} spanning CPU small-sample GP fitting ($N \le 128$), GPU Exact Enumeration ($n_{\mathrm{bits}} \le 16$), pure PyTorch CUDA ballistic/discrete Simulated Bifurcation ($16 < n_{\mathrm{bits}} \le 4096$), and VRAM-guarded QAOA / Sub-QUBO / cloud QPU plugins. Across a deterministic B1--B9 suite (14 optimization benchmarks plus B9 Ising micro-benchmarks over 8 matched seeds) on an NVIDIA GeForce RTX 3090, Q-MORBO-Mix passes 9/9 acceptance gates with zero crashes and 0.00\% duplicate recommendations, outperforms BoTorch \texttt{qLogNEHVI} on 4D continuous problems (105.0\% and 109.1\% median HV) and \texttt{ctGP} on 5D mixed engineering design (103.7\%, $p_{\mathrm{Holm}}=0.023$), improves hypervolume by +46.1\% on 200D continuous and +21.3\% on 80D four-type four-objective mixed problems under $T \le 100$, cuts evaluations by 61.9\% relative to random search (median ratio 0.381), and delivers up to 21.3$\times$ GPU-SB speedup over CPU simulated annealing with 0.00\% median gap to exact ($n \le 16$) and best-found ($n \ge 64$) energies (outperforming CPU-SA energy by up to 2.13\% at $n=1024$), while keeping peak VRAM at 24.0~MB across default-routed B1--B9 runs (45.8~MB for optional 16-qubit QAOA; 1316~MB / 1.29~GiB under 8192-candidate stress scoring).
\end{abstract}


\section{Introduction}
\label{sec:intro}
High-fidelity numerical simulations---ranging from computational fluid dynamics (CFD) in aerospace propulsion, rocket/gas-turbine combustor injector sizing, and transonic compressor blade design to structural finite-element analysis and metamaterial computer experiments~\cite{lin2024ctgp,sung2024mcgp,matsumori2022qubo}---often require minutes to hours per black-box evaluation. Designing next-generation propulsion and multiphysics systems therefore places six simultaneous demands on black-box optimization (BBO) algorithms:
\begin{enumerate}
  \item \textbf{Heterogeneous mixed-variable spaces with seamless degeneration:} simultaneous handling of continuous airfoil/nozzle coordinates, ordinal integer blade or cooling-hole counts, unordered categorical alloy or topology families, and binary architectural switches, while degenerating cleanly to purely continuous or purely discrete subspaces.
  \item \textbf{Multi-objective Pareto trade-offs with black-box constraints:} recovering potentially non-convex or disconnected Pareto fronts ($M = 2\text{--}4+$ objectives, such as thrust/efficiency versus thermal load and mass) under expensive inequality constraints.
  \item \textbf{Native GPU acceleration:} vectorized PyTorch CUDA execution across surrogate inference, candidate screening, and combinatorial subproblems without brittle external system dependencies.
  \item \textbf{Principled quantum / quantum-inspired combinatorial solving:} exploiting Ising/\allowbreak QUBO solvers (ballistic/discrete Simulated Bifurcation, QAOA, or cloud quantum annealers) where combinatorial bottlenecks genuinely arise, without hardware-simulation gimmicks.
  \item \textbf{Cross-dimensional scalability:} consistent efficacy from low-dimensional design studies ($D = 2\text{--}10$) to high-dimensional parameterized geometries ($D = 50\text{--}200+$).
  \item \textbf{Strict low-data sample efficiency:} rapid convergence starting from $N_0 = 10\text{--}20$ initial computer experiments within a total budget of $T \le 100$ evaluations.
\end{enumerate}

\paragraph{Four Fundamental Mathematical Contradictions.}
Naively stitching together off-the-shelf GP, multi-objective, and quantum modules fails because four structural contradictions arise when all six requirements act concurrently:
\begin{itemize}
  \item \textbf{(M1) High-dimensional distance concentration vs.\ low-data surrogate stability:} On $[0,1]^D$ at $D = 50\text{--}200$ and $N = 10\text{--}50$, squared pairwise distances concentrate around $D/6 \pm O(\sqrt{D})$ with vanishing coefficient of variation $O(D^{-1/2})$. Standard ARD-GP MLE with $D+2$ parameters either collapses to $K \to I_N$ or overfits noise while global acquisition wastes budget in the $2^D$ boundary corners.
  \item \textbf{(M2) Incompatible mixed metrics vs.\ QUBO bit explosion:} Treating unordered categories as integers fabricates false ordinal distances; tree-partitioned surrogates such as \texttt{ctGP}~\cite{lin2024ctgp} suffer leaf-sample starvation under many categories at $N \le 30$; and binary-expanding $D_c$ continuous variables into $B$-bit QUBO representations inflates binary width by $D_c B$, introduces $O(2^{2B})$ quadratic coefficient dynamic range that degrades Ising solver accuracy, and forfeits exact continuous gradients.
  \item \textbf{(M3) Quantum simulator exponential wall vs.\ anti-gimmick utility:} Statevector QAOA requires $2^n \times 16$~bytes (\texttt{complex128}): $16$~GiB at $n = 30$ qubits and out-of-memory (OOM) failure beyond 31 qubits on a 24~GiB GPU, while for $n \le 16$ bits simulated QAOA is orders of magnitude slower and less accurate than exact GPU enumeration. Moreover, generic quantum kernels suffer provable $O(2^{-n})$ exponential concentration~\cite{thanasilp2024concentration}, making quantum-kernel GPs fragile in high-dimensional low-data settings.
  \item \textbf{(M4) Single-objective QUBO structure vs.\ non-convex constrained Pareto fronts:} QUBO minimizes a scalar quadratic energy; linear weighted sums miss concave Pareto front segments~\cite{ayodele2023moqubo}, and constrained hypervolume improvement stalls identically at zero whenever initial designs contain no feasible solutions ($N_{\mathrm{feas}} = 0$).
\end{itemize}

\paragraph{Main Contributions.}
To reconcile (M1)--(M4) in a single, reproducible software and algorithmic architecture, we propose \textbf{Q-MORBO-Mix}, contributing:
\begin{enumerate}
  \item \textbf{Unified Four-Type Surrogate Architecture with Provable PSD Preservation:} We design a first-class four-type \texttt{VariableSpace} coupled with a Mercer-PSD additive--multiplicative mixed kernel (\texttt{DSP-MixedGP}) governed by dimension-scaled LogNormal lengthscale priors~\cite{hvarfner2024vanilla} and an automatic low-rank Bayesian Factorization Machine (\texttt{BFM-QUBO}) branch for $D_{\mathrm{disc}} \ge 100$, achieving seamless degeneration across pure-continuous, pure-discrete, and four-type mixed spaces.
  \item \textbf{Two-Stage Decoupled Multi-Objective Acquisition with Phase-I Recovery:} Avoiding binary expansion of continuous coordinates entirely, we pair normalized Augmented Tchebycheff batch QUBO generation over discrete slices with dual-space (Euclidean + Hamming) trust-region GPU projected Adam continuous refinement (over smooth log-sum-exp Augmented Tchebycheff UCB $+ \log\mathrm{PoF}$), offline feasibility repair, and exact \texttt{qLogNEHVI}/\texttt{qLogNParEGO} screening weighted by Probability of Feasibility (with automatic Phase-I recovery when $N_{\mathrm{feas}} = 0$).
  \item \textbf{Anti-Gimmick Heterogeneous \texttt{ComputeRouter}:} Grounded in empirical hardware profiling, \texttt{ComputeRouter} routes small-sample GP MLL fitting ($N \le 128$, L-BFGS-B) to CPU to eliminate host--device synchronization overhead ($\approx 2\times$ faster), routes $n_{\mathrm{bits}} \le 16$ QUBOs to millisecond GPU Exact Enumeration (0.96--1.97~ms, 0.00\% exact gap), routes $16 < n_{\mathrm{bits}} \le 4096$ to pure PyTorch CUDA ballistic/discrete Simulated Bifurcation (up to 21.3$\times$ over CPU-SA with 0.00\% median gap to best-found energies, outperforming CPU-SA energy by up to 2.13\% at $n=1024$), and guards statevector QAOA ($n \le 20$ plus live VRAM estimation) with automatic Sub-QUBO decomposition and lazy Qiskit/D-Wave/PennyLane plugins.
  \item \textbf{Rigorous Local RTX 3090 Verification Suite (B1--B9):} Across 14 deterministic optimization benchmarks (8 matched seeds = 112 full runs) plus B9 Ising scaling (10 instances $\times$ 2 families $\times$ 5 sizes), Q-MORBO-Mix passes 9/9 pre-registered acceptance gates under paired Holm--Bonferroni Wilcoxon testing and Cliff's $\delta$, saving 61.9\% of evaluations over random search while keeping peak VRAM at 24.0~MB across default-routed B1--B9 runs (45.8~MB for optional 16-qubit QAOA; 1316~MB / 1.29~GiB under 8192-candidate stress scoring).
\end{enumerate}

\section{Related Work}
\label{sec:related}
\paragraph{Mixed-Variable Bayesian Optimization and Computer Experiments.}
Early mixed-space optimizers relied on continuous relaxation and rounding, causing repeated evaluations and stagnation. \texttt{CoCaBO}~\cite{ru2020cocabo} introduced an additive--multiplicative mixed kernel paired with multi-armed bandits, while \texttt{CASMOPOLITAN}~\cite{wan2021casmopolitan} introduced interleaved Euclidean and Hamming trust regions for high-dimensional categorical and mixed spaces. Probabilistic Reparameterization (\texttt{PR})~\cite{daulton2022pr} enabled differentiable mixed acquisition inside BoTorch~\cite{balandat2020botorch}, and \texttt{BODi}~\cite{deshwal2023bodi} and \texttt{Bounce}~\cite{papenmeier2023bounce} pushed combinatorial and mixed BO to 100D+ via binary dictionary embeddings and nested subspaces. From the statistical design of computer experiments perspective, \texttt{ctGP}~\cite{lin2024ctgp} partitions continuous GPs across categorical trees for thermal/cooling systems, \texttt{mcGP}~\cite{sung2024mcgp} targets mesh-clustered PDE emulators, and \citet{sheikh2022mixedmo} studied mixed-variable multi-objective BO. None of these frameworks simultaneously unify four-type mixed spaces, non-convex multi-objective hypervolume improvement, high-dimensional low-data priors, and GPU/QUBO combinatorial solvers.

\paragraph{High-Dimensional Low-Data and Multi-Objective BO.}
Local trust-region frameworks---\texttt{TuRBO}~\cite{eriksson2019turbo}, \texttt{SCBO}~\cite{eriksson2021scbo}, and \texttt{MORBO}~\cite{daulton2022morbo}---curb boundary oversampling through parallel local models, whereas \texttt{SAASBO}~\cite{eriksson2021saasbo}, \texttt{ALEBO}~\cite{letham2020alebo}, and \texttt{BaxUS}~\cite{papenmeier2022baxus} target low effective dimensionality via sparse Horseshoe priors or adaptive subspaces. Critically, \citet{hvarfner2024vanilla} proved that dimension-scaled LogNormal lengthscale priors (\texttt{DSP-GP}) recover strong high-dimensional BO performance at zero extra computational cost. For multi-objective trade-offs, \texttt{ParEGO}~\cite{knowles2006parego} pioneered Augmented Tchebycheff scalarization, while \texttt{qEHVI}, \texttt{qNEHVI}, and log-stabilized \texttt{qLogNEHVI}/\texttt{qLogNParEGO}~\cite{daulton2020qehvi,daulton2021qnehvi,ament2023qlogei} represent the differentiable hypervolume gold standard alongside proxy-free \texttt{NSGA-II}~\cite{deb2002nsgaii}.

\paragraph{Quantum and Ising-Machine Black-Box Optimization.}
\texttt{BOCS}~\cite{baptista2018bocs} pioneered sparse Bayesian quadratic models over binary structures, while \texttt{FMQA}~\cite{kitai2020fmqa,tamura2026fmqa} coupled Factorization Machines~\cite{rendle2010fm} with quantum/Ising annealing, extended to integer variables~\cite{seki2022integer}, continuous random subspace coding~\cite{izawa2022continuous}, structural resonance design~\cite{matsumori2022qubo}, polynomial-kernel GP QUBO acquisition~\cite{minamoto2025polykernel}, comparative combinatorial QUBO acquisition optimization~\cite{doi2026quboacq}, multi-objective QUBO scalarisation~\cite{ayodele2023moqubo}, and multi-objective alloy recycling via FMQA~\cite{plehn2026mofmqa}. On the solver front, adiabatic, ballistic, and discrete Simulated Bifurcation (\texttt{aSB}/\texttt{bSB}/\texttt{dSB})~\cite{goto2019asb,goto2021bsb} deliver massive GPU matrix-multiply parallelism, whereas \texttt{QAOA}~\cite{farhi2014qaoa,blekos2024qaoa}, warm-start QAOA~\cite{egger2021warmstart}, and Pauli-correlation encoding~\cite{sciorilli2025pauli} advance gate-based quantum optimization. Because generic quantum-kernel GPs~\cite{rapp2024qgp} suffer provable $O(2^{-n})$ exponential concentration~\cite{thanasilp2024concentration}, while theoretical quantum BO algorithms such as Q-GP-UCB~\cite{dai2023qbo} rely on fault-tolerant quantum query subroutines unavailable on near-term hardware, Q-MORBO-Mix deliberately preserves classical PSD mixed GPs for statistical inference and routes Ising/quantum backends strictly to discrete QUBO acquisition subproblems. Table~\ref{tab:related} summarizes this positioning.

\begin{table}[htbp]
\centering
\caption{Capability comparison between Q-MORBO-Mix and representative optimization frameworks.}
\label{tab:related}
\resizebox{\textwidth}{!}{%
\begin{tabular}{lccccc}
\toprule
Method / Family & Mixed Space & Pure-C / Pure-D & Non-Convex MO & High-D Low-Data & GPU + QUBO / Quantum \\
\midrule
NSGA-II~\cite{deb2002nsgaii} & Yes & Yes / Yes & Yes & Weak ($T \le 100$) & CPU only \\
ctGP~\cite{lin2024ctgp} & Cont+Cat only & No / No & Single/Ext. & Leaf starvation & CPU only \\
CASMOPOLITAN~\cite{wan2021casmopolitan} & Yes & No / Yes & Single-Obj & Yes (Dual TR) & Local search only \\
Bounce~\cite{papenmeier2023bounce} & Yes & Yes / Yes & Single-Obj & Yes (Nested) & No QUBO \\
MORBO~\cite{daulton2022morbo} & Continuous & Yes / No & Yes (TS-HVI) & Yes (Multi-TR) & GPU, no QUBO \\
DSP-GP~\cite{hvarfner2024vanilla} & Continuous & Yes / No & Single/MO & Yes (DSP Prior) & GPU, no QUBO \\
FMQA / MO-FMQA~\cite{kitai2020fmqa,plehn2026mofmqa} & Bit-encoded & No / Yes & Scalarized & No GP variance & Ising / QA only \\
\textbf{Q-MORBO-Mix (Ours)} & \textbf{4-Type Native} & \textbf{Yes / Yes} & \textbf{Yes (AT + qLogNEHVI)} & \textbf{Yes (DSP+TR+BFM)} & \textbf{CUDA Exact/SB/QAOA} \\
\bottomrule
\end{tabular}}
\end{table}

\section{Methodology}
\label{sec:method}

\subsection{Unified Four-Type Variable Space and Seamless Degeneration}
Let a candidate design vector be $\mathbf{x} \in \mathcal{X}$, explicitly separating four first-class variable types:
(i) \texttt{continuous} coordinates mapped affinely to $[0, 1]$ from physical bounds $[l_j, u_j]$;
(ii) \texttt{integer} (ordinal) variables of cardinality $K$ retaining ordered Euclidean smoothness in the surrogate kernel while using thermometer encoding ($K - 1$ bits for $K \le 8$) or compact binary encoding ($\lceil \log_2 K \rceil$ bits for $K > 8$) in discrete QUBO construction to curb $O(K^2)$ coefficient dynamic-range blowup;
(iii) \texttt{categorical} variables ($C_j$ unordered levels) equipped with permutation-invariant Hamming kernels and one-hot QUBO bit groups $\mathcal{G}_{\mathrm{oh}}$ paired with deterministic offline feasibility repair $\Pi_{\mathrm{feas}}$; and
(iv) \texttt{binary} variables $z_i \in \{0,1\}$ mapped directly to Ising spins $s_i = 2z_i - 1 \in \{-1,+1\}$.
To keep notation unambiguous across surrogate modeling and acquisition decoupling, we write $\mathbf{x} = (\mathbf{x}_{\mathrm{num}}, \mathbf{x}_{\mathrm{nom}})$ for the surrogate kernel split---where $\mathrm{num} = \{\text{continuous}, \text{integer}\}$ ($d_{\mathrm{num}}$ dims) and $\mathrm{nom} = \{\text{categorical}, \text{binary}\}$ ($d_{\mathrm{nom}}$ dims)---and $\mathbf{x} = (\mathbf{x}_{\mathrm{cont}}, \mathbf{x}_{\mathrm{disc}})$ for the acquisition decoupling split, where $\mathrm{disc} = \{\text{integer}, \text{categorical}, \text{binary}\}$ ($d_{\mathrm{disc}}$ dims). Continuous variables $\mathbf{x}_{\mathrm{cont}}$ are \emph{never} binary-expanded into QUBO. When $d_{\mathrm{disc}} = 0$, the discrete QUBO stage is skipped and Q-MORBO-Mix degenerates seamlessly to pure-continuous DSP-MORBO; when $d_{\mathrm{cont}} = 0$, continuous refinement is skipped and the engine operates purely in discrete space.

\subsection{Dimension-Scaled PSD Mixed Surrogates and High-D Discrete Branch}
For each objective $f_m$ ($m=1,\dots,M$) and inequality constraint $g_l$ ($l=1,\dots,C$), \texttt{DSP-MixedGP} fits an independent GP equipped with a three-scale additive--multiplicative mixed kernel~\cite{ru2020cocabo,wan2021casmopolitan} matching our BoTorch implementation:
\begin{align}
k_{\mathrm{mix}}(\mathbf{x}, \mathbf{x}') &= \sigma_c^2\, k_{\mathrm{num}}^{(a)}(\mathbf{x}_{\mathrm{num}}, \mathbf{x}'_{\mathrm{num}}) + \sigma_d^2\, k_{\mathrm{nom}}^{(a)}(\mathbf{x}_{\mathrm{nom}}, \mathbf{x}'_{\mathrm{nom}}) \nonumber \\
&\quad + \sigma_m^2\, k_{\mathrm{num}}^{(m)}(\mathbf{x}_{\mathrm{num}}, \mathbf{x}'_{\mathrm{num}})\, k_{\mathrm{nom}}^{(m)}(\mathbf{x}_{\mathrm{nom}}, \mathbf{x}'_{\mathrm{nom}}),
\label{eq:kmix}
\end{align}
with learnable positive scales $\sigma_c^2, \sigma_d^2, \sigma_m^2 > 0$, Mat\'ern-5/2 ARD numerical kernels $k_{\mathrm{num}}$, and averaged exponential ARD Hamming kernels $k_{\mathrm{nom}}(\mathbf{x}_{\mathrm{nom}}, \mathbf{x}'_{\mathrm{nom}}) = \exp\!\bigl(-\tfrac{1}{d_{\mathrm{nom}}}\sum_{j=1}^{d_{\mathrm{nom}}} \mathbb{I}[x_{\mathrm{nom},j} \neq x'_{\mathrm{nom},j}] / \ell_j\bigr)$. To prevent high-dimensional kernel collapse at zero extra runtime cost without knowing the unknown intrinsic effective dimension $d_e$, each lengthscale receives the dimension-scaled LogNormal prior of \citet{hvarfner2024vanilla} parameterized by the \emph{known} ambient kernel dimensionality $d$ ($d = d_{\mathrm{num}}$ for numerical kernels and $d = D$ for nominal kernels):
\begin{equation}
\ln \ell_j \sim \mathcal{N}\!\left(\mu_0 + \tfrac{1}{2}\ln d,\; \sigma_0^2\right), \quad \mu_0 = \sqrt{2},\; \sigma_0 = \sqrt{3}.
\label{eq:dsp}
\end{equation}

\begin{proposition}[Mercer PSD Preservation]
For any Mat\'ern-5/2 ARD kernels $k_{\mathrm{num}}^{(a)}, k_{\mathrm{num}}^{(m)} \succeq 0$, averaged exponential ARD Hamming kernels $k_{\mathrm{nom}}^{(a)}, k_{\mathrm{nom}}^{(m)} \succeq 0$, positive output scales $\sigma_c^2, \sigma_d^2, \sigma_m^2 > 0$, and observation jitter $\sigma_n^2 > 0$, the Gram matrix $K_{\mathrm{mix}}(X, X) + \sigma_n^2 I_N$ induced by Eq.~\eqref{eq:kmix} is strictly symmetric positive definite for every finite design $X \subset \mathcal{X}$.
\end{proposition}
\begin{proof}[Proof sketch]
Each coordinate indicator $\mathbb{I}[x_{\mathrm{nom},j} \neq x'_{\mathrm{nom},j}]$ on a finite alphabet is conditionally negative definite (CND). Because non-negative weighted sums preserve CND, the ARD-weighted averaged Hamming distance $d_{H,\boldsymbol{\ell}}(\mathbf{x}_{\mathrm{nom}}, \mathbf{x}'_{\mathrm{nom}}) = \tfrac{1}{d_{\mathrm{nom}}}\sum_{j=1}^{d_{\mathrm{nom}}} \mathbb{I}[x_{\mathrm{nom},j} \neq x'_{\mathrm{nom},j}]/\ell_j$ ($\ell_j > 0$) is CND, hence $k_{\mathrm{nom}} = \exp(-d_{H,\boldsymbol{\ell}}) \succeq 0$ by Schoenberg's theorem. Because the PSD kernel cone is closed under positive linear combinations and Schur (Hadamard) products, Eq.~\eqref{eq:kmix} is PSD, and adding $\sigma_n^2 I_N \succ 0$ guarantees strict positive definiteness.
\end{proof}

For purely discrete high-dimensional problems ($D_{\mathrm{disc}} \ge 100$), Q-MORBO-Mix automatically engages an ensemble Bayesian Factorization Machine (\texttt{BFM-QUBO})~\cite{rendle2010fm,kitai2020fmqa} with low-rank factors $k \ll D_{\mathrm{disc}}$ ($O(n_{\mathrm{bits}} k)$ parameters), providing posterior dispersion via ensemble sampling and exact QUBO extraction without second-order truncation error. Whenever $D > D_{\mathrm{TR}} = 15$, $K_{\mathrm{TR}}$ parallel dual-space trust regions $\mathcal{T}_r = (\mathcal{T}_{r,\mathrm{cont}} \times \mathcal{T}_{r,\mathrm{disc}})$ maintain ARD-scaled Euclidean hypercubes and Hamming balls centered on diverse Pareto anchors~\cite{daulton2022morbo,wan2021casmopolitan}, suppressing $2^D$ boundary oversampling.

\subsection{Two-Stage Decoupled Acquisition and Anti-Gimmick ComputeRouter}
To bridge single-objective QUBO solvers with non-convex Pareto fronts, all objectives are mapped internally to standardized maximization utilities $u_m(\mathbf{x}) \in [0, 1]$ with utopia reference $u_m^* = 1.05$. Each iteration samples $B$ simplex weights $\mathbf{w}^{(b)} \in \Delta^{M-1}$ and minimizes the normalized Augmented Tchebycheff regret ($\rho = 0.05$)~\cite{knowles2006parego,ayodele2023moqubo}:
\begin{equation}
g_{\mathrm{AT}}(\mathbf{y}; \mathbf{w}^{(b)}) = \max_{m=1,\dots,M}\bigl\{w_m^{(b)}(u_m^* - u_m)\bigr\} + \rho \sum_{m=1}^{M} w_m^{(b)}(u_m^* - u_m), \quad \rho = 0.05.
\label{eq:tcheb}
\end{equation}
Conditioned on continuous trust-region anchors $\mathbf{x}_{\mathrm{cont}}^{(r)}$, Thompson/LCB posterior draws of Eq.~\eqref{eq:tcheb} over the discrete slice are distilled into $B$ batched QUBO objectives with soft one-hot penalties $P_{\mathrm{oh}}$:
\begin{equation}
E_{\mathrm{QUBO}}^{(b)}(\mathbf{z}) = \mathbf{z}^\top Q^{(b)} \mathbf{z} + (\mathbf{h}^{(b)})^\top \mathbf{z} + P_{\mathrm{oh}} \sum_{g \in \mathcal{G}_{\mathrm{oh}}} \left(\sum_{k \in g} z_k - 1\right)^2, \quad \mathbf{z} \in \{0, 1\}^{n_{\mathrm{bits}}}.
\label{eq:qubo}
\end{equation}

\begin{proposition}[Exact Binary--Ising Energy Equivalence]
Given any QUBO $(Q, \mathbf{h})$, first symmetrize $Q_s = \tfrac{1}{2}(Q + Q^\top)$ and absorb the diagonal into the linear term using the binary identity $z_i^2 = z_i$: $\mathbf{h}_{\mathrm{eff}} = \mathbf{h} + \mathrm{diag}(Q_s)$ and $Q_{\mathrm{off}} = Q_s - \mathrm{diag}(\mathrm{diag}(Q_s))$ (zero diagonal). Under the bijection $z_i = (1 + s_i)/2$ ($s_i \in \{-1,+1\}$), defining ferromagnetic couplings $J = -\tfrac{1}{2} Q_{\mathrm{off}}$, linear fields $\tilde{\mathbf{h}} = -\tfrac{1}{2}(\mathbf{h}_{\mathrm{eff}} + Q_{\mathrm{off}} \mathbf{1})$, and offset $C_0 = \tfrac{1}{4}\mathbf{1}^\top Q_{\mathrm{off}} \mathbf{1} + \tfrac{1}{2}\mathbf{h}_{\mathrm{eff}}^\top \mathbf{1}$ yields $E_{\mathrm{QUBO}}(\mathbf{z}) = -\tfrac{1}{2}\mathbf{s}^\top J \mathbf{s} - \tilde{\mathbf{h}}^\top \mathbf{s} + C_0$ identically for all $\mathbf{z} \in \{0,1\}^{n_{\mathrm{bits}}}$ (including non-zero diagonal terms induced by Eq.~\eqref{eq:qubo}; verified to $\le 10^{-10}$ in unit tests).
\end{proposition}

\paragraph{Anti-Gimmick Heterogeneous Routing.}
\texttt{ComputeRouter} eliminates both low-dimensional GPU/quantum slowdowns and high-qubit OOM crashes via explicit deterministic rules:
\begin{itemize}
  \item \textbf{Heterogeneous CPU/GPU GP Fitting:} Small-sample ($N \le 128$) \texttt{DSP-MixedGP} L-BFGS-B MLL fitting executes on CPU (avoiding small-matrix CUDA synchronization latency, yielding $\approx 2\times$ faster end-to-end BO), while large candidate pools ($N_{\mathrm{cand}} \ge 2048$), \texttt{BFM-QUBO}, \texttt{Exact}, \texttt{GPU-SB}, and \texttt{QAOA} run on RTX 3090 CUDA.
  \item \textbf{Tier 1 ($n_{\mathrm{bits}} \le 16$):} Vectorized PyTorch GPU Exact Enumeration solves all $2^{n_{\mathrm{bits}}}$ states globally in milliseconds (0.00\% gap).
  \item \textbf{Tier 2 ($16 < n_{\mathrm{bits}} \le 4096$, default):} Pure PyTorch CUDA Ballistic/Discrete Simulated Bifurcation (\texttt{bSB}/\texttt{dSB})~\cite{goto2021bsb} first homogenizes the linear field $\tilde{\mathbf{h}}$ via an auxiliary spin into the $(n_{\mathrm{bits}}+1)\times(n_{\mathrm{bits}}+1)$ symmetric matrix $\tilde{J} = \bigl[\begin{smallmatrix} J & \tilde{\mathbf{h}} \\ \tilde{\mathbf{h}}^\top & 0 \end{smallmatrix}\bigr]$ and evolves $B \times R$ batched trajectories via zero-sync symplectic Euler updates in $O(n_{\mathrm{bits}}^2)$ memory with adaptive steps ($n \le 128 \to 120$, $n \le 512 \to 160$, $n > 512 \to 190$):
  \begin{equation}
  \mathbf{y}_{t+1} = \mathbf{y}_t + \Delta t\bigl[(a(t) - a_0)\mathbf{x}_t + c_0 \tilde{J}\,\psi(\mathbf{x}_t)\bigr], \qquad \mathbf{x}_{t+1} = \mathbf{x}_t + \Delta t\, a_0 \mathbf{y}_{t+1},
  \label{eq:sb}
  \end{equation}
  where $\psi(\mathbf{x}) = \mathbf{x}$ for bSB and $\psi(\mathbf{x}) = \mathrm{sgn}(\mathbf{x})$ for the default dSB ($\Delta t = 1.25, a_0 = 1.0$), subject to the inelastic wall condition: whenever $|x_{t+1,i}| > 1$, clamp $x_{t+1,i} \leftarrow \mathrm{sgn}(x_{t+1,i})$ and reset momentum $y_{t+1,i} \leftarrow 0$. Final spins are recovered as $\mathbf{s} = s_{\mathrm{aux}}\,\mathrm{sgn}(\mathbf{x}_{1:n_{\mathrm{bits}}})$.
  \item \textbf{Tier 3 (Quantum Plugin):} Differentiable PyTorch CUDA statevector QAOA~\cite{farhi2014qaoa,egger2021warmstart} enforces $n_{\mathrm{bits}} \le 20$ and live VRAM estimation ($2^n \cdot 8\text{ B}\cdot \gamma_{\mathrm{auto}} < 0.5\,\mathrm{VRAM}_{\mathrm{free}}$ for default \texttt{complex64} with $\gamma_{\mathrm{auto}}=14$; 16~B for \texttt{complex128}), automatically delegating larger instances to marginal-impact \texttt{SubQUBODecomposer} (block size $\le 16$), alongside lazy-import Qiskit, D-Wave, and PennyLane plugins.
\end{itemize}

\subsection{Continuous Refinement, Exact Multi-Objective Screening, and Phase-I Recovery}
\begin{figure}[htbp]
  \centering
  \includegraphics[width=0.98\textwidth]{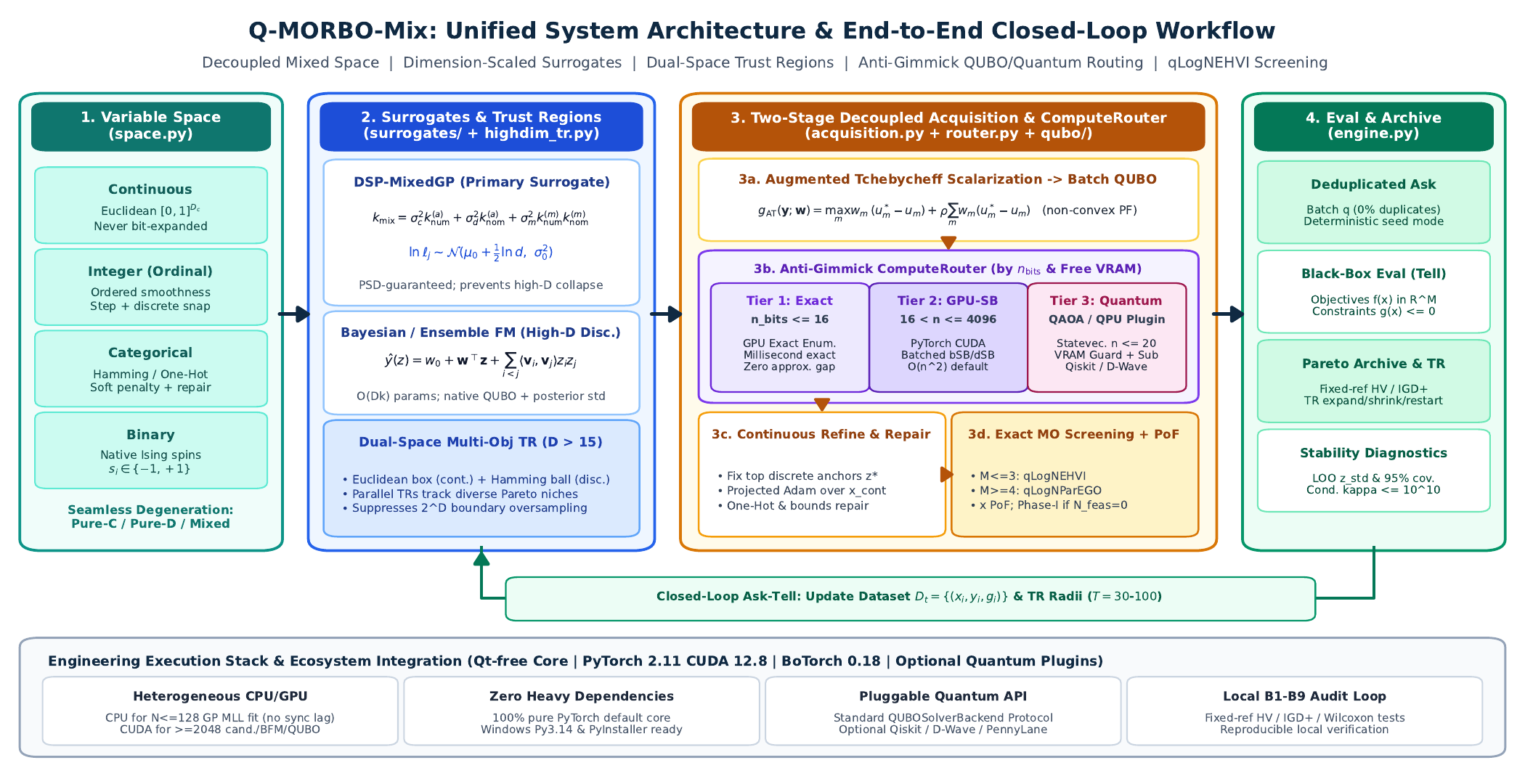}
  \caption{End-to-end architecture and closed-loop ask--tell workflow of Q-MORBO-Mix, unifying four-type \texttt{VariableSpace}, \texttt{DSP-MixedGP} / \texttt{BFM-QUBO} surrogates, dual-space trust regions, anti-gimmick \texttt{ComputeRouter}, GPU projected Adam continuous refinement, and exact \texttt{qLogNEHVI} / \texttt{PoF} screening.}
  \label{fig:arch}
\end{figure}

\begin{figure}[htbp]
  \centering
  \includegraphics[width=0.96\textwidth]{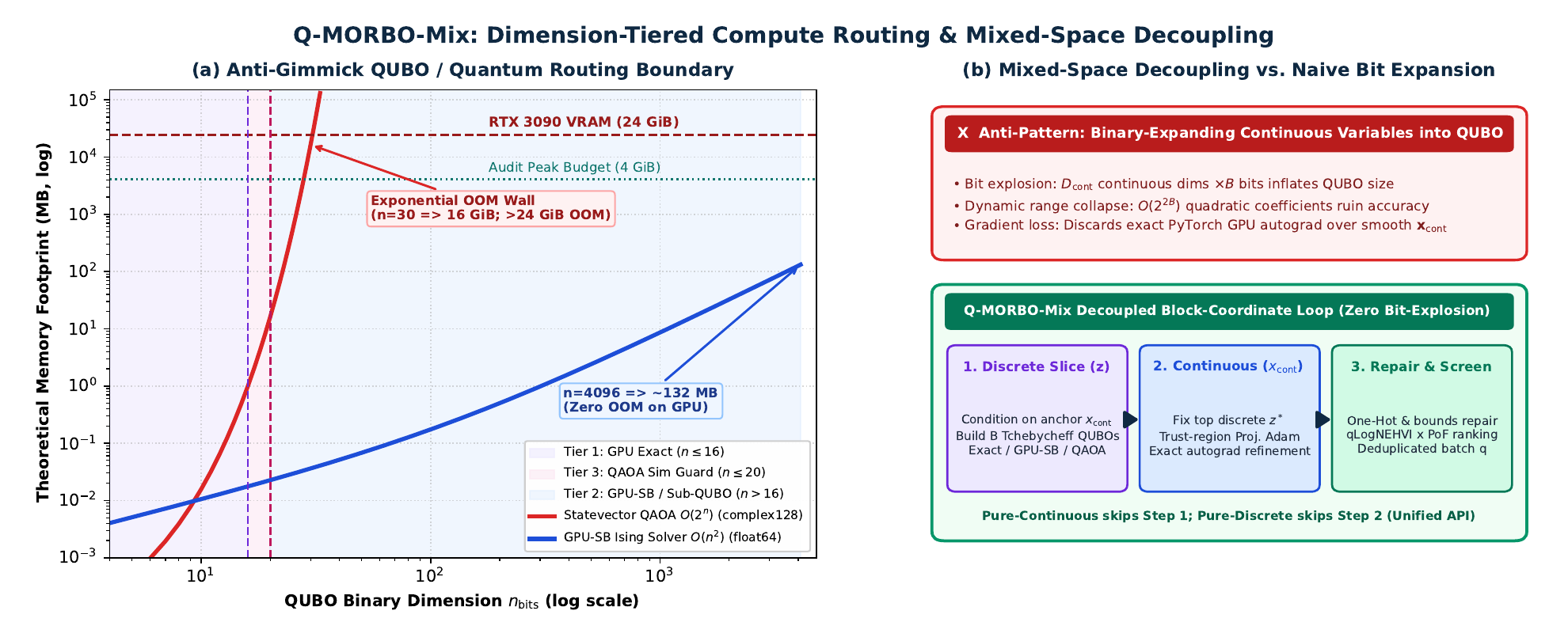}
  \caption{(a) Analytical memory scaling of $O(2^n)$ statevector QAOA versus $O(n^2)$ GPU-SB across anti-gimmick \texttt{ComputeRouter} tiers on an RTX 3090 (24~GiB VRAM); (b) Mixed-space decoupled block-coordinate alternation versus the naive continuous bit-expansion anti-pattern.}
  \label{fig:router}
\end{figure}

Following offline feasibility repair $\Pi_{\mathrm{feas}}$ on top discrete anchors $\mathbf{z}^*$, continuous coordinates $\mathbf{x}_{\mathrm{cont}}$ are refined inside $\mathcal{T}_{r,\mathrm{cont}}$ via GPU projected Adam autograd optimization (\texttt{lr}$=0.08$, 20 steps) over a smooth log-sum-exp ($\tau = 0.02$) Augmented Tchebycheff UCB $+ \log \mathrm{PoF}$ objective. All candidates are strictly deduplicated against observed points $\mathcal{D}_t$ and ranked by exact \texttt{qLogNEI} ($M=1$), \texttt{qLogNEHVI} ($M \in \{2,3\}$), or \texttt{qLogNParEGO} ($M \ge 4$)~\cite{ament2023qlogei}, weighted by the black-box Probability of Feasibility ($g_l(\mathbf{x}) \le 0$ feasible):
\begin{equation}
\mathrm{PoF}(\mathbf{x}) = \prod_{l=1}^{C} \Phi\!\left(\frac{-\mu_{g_l}(\mathbf{x})}{\sigma_{g_l}(\mathbf{x})}\right).
\label{eq:pof}
\end{equation}
When $N_{\mathrm{feas}} = 0$, Q-MORBO-Mix automatically activates Phase-I feasibility recovery by maximizing $\log \mathrm{PoF}(\mathbf{x}) - 0.1\sum_{l=1}^{C}\max(\mu_{g_l}(\mathbf{x}), 0)$ (preventing deep-infeasible tail saturation) until the first feasible design is obtained. Figs.~\ref{fig:arch}--\ref{fig:router} and Algorithm~\ref{alg:qmorbo} illustrate the complete system.

\begin{algorithm}[htbp]
\caption{Q-MORBO-Mix Closed-Loop Ask--Tell Optimization}
\label{alg:qmorbo}
\begin{algorithmic}[1]
\Require VariableSpace $\mathcal{X} = \mathcal{X}_{\mathrm{cont}} \times \mathcal{X}_{\mathrm{disc}}$, objectives $M$, constraints $C$, budget $T$, initial $N_0$, batch $q$, $D_{\mathrm{TR}}=15$
\Ensure Non-dominated feasible Pareto archive $\mathcal{P}^*$
\State Evaluate $N_0$ space-filling samples (Sobol/LHS) $\to \mathcal{D}_0$; initialize $K_{\mathrm{TR}}$ dual-space TRs if $D > D_{\mathrm{TR}}$.
\For{$t = N_0$ to $T$ step $q$}
  \State Select heterogeneous devices via \texttt{ComputeRouter}($|\mathcal{D}_t|, D, \mathrm{VRAM}_{\mathrm{free}}$): CPU for $N \le 128$ GP MLL fit (L-BFGS-B); CUDA for large candidate pools, BFM, and QUBO solvers.
  \State Fit \texttt{DSP-MixedGP} (Eqs.~\eqref{eq:kmix}--\eqref{eq:dsp}) or \texttt{BFM-QUBO} ($D_{\mathrm{disc}} \ge 100$ pure discrete).
  \If{$N_{\mathrm{feas}} = 0$ and $C > 0$} \Comment{Phase-I Feasibility Recovery}
    \State Select $\mathbf{x}_{\mathrm{next}}$ maximizing $\log \mathrm{PoF}(\mathbf{x}) - 0.1\sum_{l=1}^{C}\max(\mu_{g_l}(\mathbf{x}), 0)$ (Eq.~\eqref{eq:pof}); \textbf{continue} to evaluation.
  \EndIf
  \State Sample $B$ simplex weights $\mathbf{w}^{(b)}$ and build Augmented Tchebycheff regret objectives (Eq.~\eqref{eq:tcheb}).
  \If{$d_{\mathrm{disc}} > 0$} \Comment{Stage 1: Discrete Subspace via Anti-Gimmick QUBO Routing}
    \State Solve batched QUBOs (Eq.~\eqref{eq:qubo}) via GPU Exact ($n \le 16$) / GPU-SB (Eq.~\eqref{eq:sb}) / guarded QAOA; apply feasibility repair $\Pi_{\mathrm{feas}}$.
  \EndIf
  \If{$d_{\mathrm{cont}} > 0$} \Comment{Stage 2: Continuous GPU Projected Adam Refinement}
    \State Fix top discrete anchors $\mathbf{z}^*$; refine $\mathbf{x}_{\mathrm{cont}} \in \mathcal{T}_{r,\mathrm{cont}}$ via GPU projected Adam over smooth log-sum-exp Augmented Tchebycheff UCB $+ \log\mathrm{PoF}$.
  \EndIf
  \State Deduplicate candidates against $\mathcal{D}_t$; screen top-$q$ via \texttt{qLogNEI} ($M=1$), \texttt{qLogNEHVI} ($M \in \{2,3\}$), or \texttt{qLogNParEGO} ($M \ge 4$) $\times \mathrm{PoF}(\mathbf{x})$.
  \State Evaluate black-box $f(\mathbf{x}_{\mathrm{next}}), g(\mathbf{x}_{\mathrm{next}})$; update $\mathcal{D}_{t+q}$, $\mathcal{P}^*$, and trust-region radii.
\EndFor
\State \Return $\mathcal{P}^*$
\end{algorithmic}
\end{algorithm}

\section{Experimental Setup}
\label{sec:setup}
We evaluate Q-MORBO-Mix on a deterministic local benchmark suite (B1--B9, Table~\ref{tab:b1b9_spec}) covering pure continuous (4D--200D, convex/non-convex, constrained), pure discrete (12D--100D binary and 15D categorical+integer), mixed four-type spaces (5D--80D, 2M--4M), extreme low-data regimes ($N_0=10 \to T=30$), and B9 Ising spin-glass / Max-Cut micro-benchmarks ($n_{\mathrm{bits}} \in \{12, 16, 64, 256, 1024\}$). Five reference baselines are evaluated under identical matched conditions: Random/Sobol, NSGA-II (\texttt{pymoo}), BoTorch ARD-GP with \texttt{qLogNEHVI}, \texttt{ctGP}~\cite{lin2024ctgp}, and vectorized CPU Simulated Annealing / Exact Enumeration (B9). All algorithms share identical initial designs $X_0$ per seed across 8 matched seeds ($\{0,\dots,7\}$) on the testbed in Table~\ref{tab:hw}. Multi-objective quality is evaluated via fixed-reference-point hypervolume (HV, higher is better) and $\mathrm{IGD}^+$, with pairwise significance determined by two-sided paired Wilcoxon signed-rank tests with Holm--Bonferroni correction ($\alpha=0.05$) and Cliff's $\delta$ effect sizes.

\begin{table}[htbp]
\centering
\caption{Specification of the deterministic B1--B9 verification benchmark suite.}
\label{tab:b1b9_spec}
\resizebox{\textwidth}{!}{%
\begin{tabular}{lllllll}
\toprule
ID & Variable Space & Dim ($D$) & Obj/Cons & Benchmark Functions & Budget ($N_0 \to T$) & Primary Audit Goal \\
\midrule
B1 & Pure Continuous & 4D & 2M/0C & ZDT1 (convex) \& ZDT2 (non-convex) & $12 \to 50$ & Non-convex PF \& $\ge 95\%$ BoTorch parity \\
B2 & Pure Continuous & 20D & 3M/2C & DTLZ2 \& C2-DTLZ2 (disconnected) & $20 \to 80$ & 3-obj coverage, PoF \& Phase-I recovery \\
B3 & Pure Continuous & 100/200D & 1M \& 2M & Embedded Rosenbrock \& ZDT1 & $20 \to 100$ & DSP prior + TR anti-curse of dimensionality \\
B4 & Pure Discrete (Bin) & 12/30/100D & 1M \& 2M & Max-Cut, 0-1 Knapsack, Spin-Glass & $15\text{--}20 \to 60\text{--}100$ & Exact(12D) vs GPU-SB(30/100D) QUBO \\
B5 & Pure Discrete (C+I) & 15D & 2M/0C & Multi-Obj Pest Control (Cat+Int) & $15 \to 60$ & Permutation invariance \& ordinal smoothness \\
B6 & Mixed (C+I+Cat) & 5D & 2M/0C & Mixed Welded-Beam Design & $12 \to 50$ & Head-to-head vs \texttt{ctGP} baseline \\
B7 & Mixed (4-Type) & 25D / 80D & 3M \& 4M & Mixed-DTLZ2 \& Mixed-HighD (4M) & $20 \to 80\text{--}100$ & End-to-end 6-req \& 4-obj stress test \\
B8 & Extreme Low-Data & 10D Mixed & 2M/0C & 10D Mixed Engineering Stress & $10 \to 30$ & Zero Cholesky failure \& calibration \\
B9 & QUBO Micro-Bench & 12--1024 bits & Ising & SK Spin Glass \& Max-Cut & 10 inst./size & Exact / GPU-SB / QAOA / CPU-SA scaling \\
\bottomrule
\end{tabular}}
\end{table}

\begin{table}[htbp]
\centering
\caption{Local hardware and software environment for all RTX 3090 experiments.}
\label{tab:hw}
\begin{tabular}{lp{0.72\textwidth}}
\toprule
Component & Verified Specification \\
\midrule
GPU \& VRAM & NVIDIA GeForce RTX 3090 (24.0~GB GDDR6X, Ampere CC 8.6) \\
OS \& Python & Windows 11 (x64), Python 3.14.3 (\texttt{uv} environment \texttt{.venv314}) \\
Deep Learning \& BO & PyTorch 2.11.0+cu128 (CUDA 12.8), BoTorch 0.18.1, GPyTorch 1.15.2 \\
Scientific \& Baselines & NumPy 2.4.2, SciPy 1.17.0, scikit-learn 1.8.0, \texttt{pymoo} 0.6.1.6 \\
Reproducibility & 8 matched seeds $\{0,\dots,7\}$, shared $X_0$, fixed HV reference points, \texttt{deterministic=True} \\
\bottomrule
\end{tabular}
\end{table}

\section{Results and Discussion}
\label{sec:results}

\subsection{Overall B1--B8 Continuous, Discrete, and Mixed-Variable Performance}
\begin{figure}[htbp]
  \centering
  \includegraphics[width=0.98\textwidth]{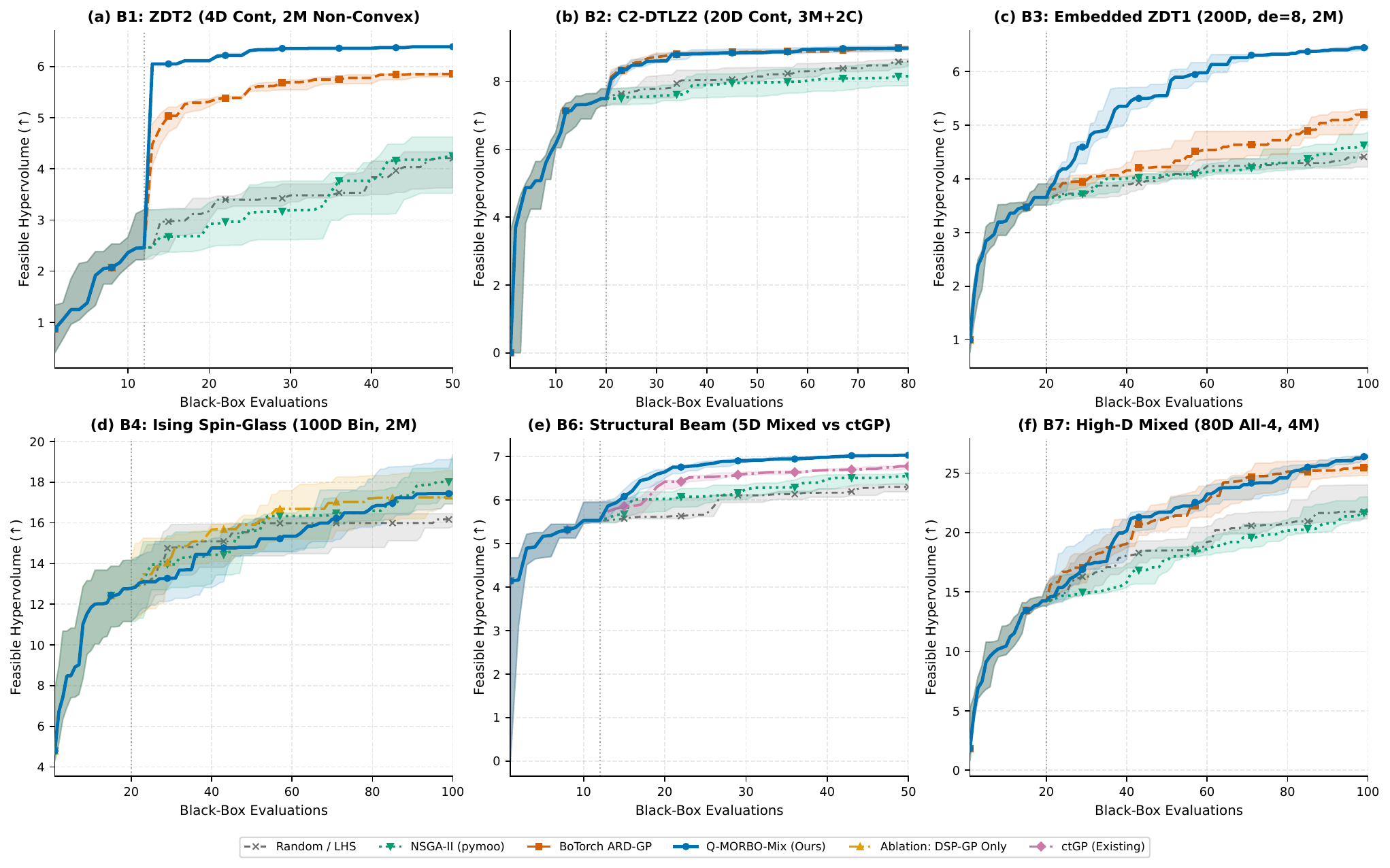}
  \caption{Anytime hypervolume and objective convergence trajectories (median and IQR shading across 8 matched seeds on RTX 3090) spanning continuous, constrained, high-D, pure-discrete, and 80D four-type mixed benchmarks.}
  \label{fig:conv}
\end{figure}

\begin{figure}[htbp]
  \centering
  \includegraphics[width=0.98\textwidth]{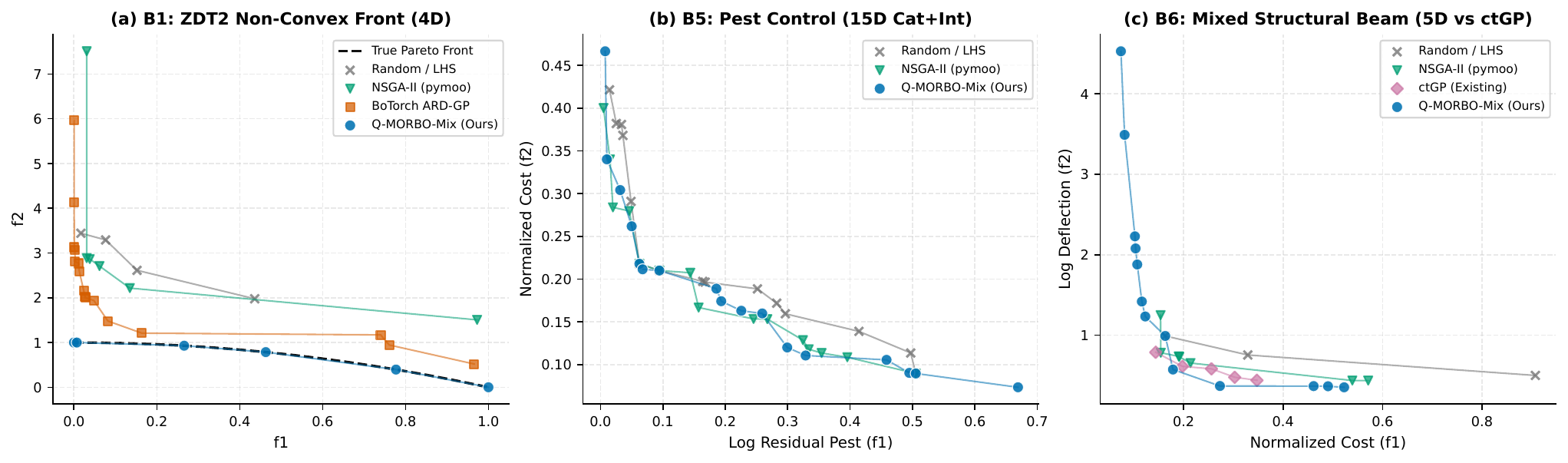}
  \caption{Recovered non-dominated Pareto fronts on non-convex B1 ZDT2 (4D), pure-discrete B5 Pest Control (15D Cat+Int), and B6 Mixed Structural Beam (5D vs.\ \texttt{ctGP}).}
  \label{fig:pf}
\end{figure}

Table~\ref{tab:b1b8} and Figs.~\ref{fig:conv}, \ref{fig:pf}, and \ref{fig:hm} present complete RTX 3090 benchmark results across all 14 optimization problems. Q-MORBO-Mix achieves higher median performance than Random on \textbf{14/14 (100\%)} benchmarks (\textbf{12/14} statistically significant at $p_{\mathrm{Holm}} < 0.05$, 0 losses) and higher median performance than NSGA-II on \textbf{13/14 (92.9\%)} benchmarks (\textbf{11/14} statistically significant at $p_{\mathrm{Holm}} < 0.05$, zero statistically significant losses).
On low-dimensional continuous benchmarks (B1), seamless pure-continuous degeneration outperforms BoTorch \texttt{qLogNEHVI} by +5.0\% on ZDT1 (HV 6.757 vs.\ 6.433, $p_{\mathrm{Holm}}=0.023$) and +9.1\% on non-convex ZDT2 (HV 6.386 vs.\ 5.853, $p_{\mathrm{Holm}}=0.023$).
On high-dimensional low-data continuous benchmarks (B3, $T=100$), standard ARD-GP degrades under distance concentration, whereas Q-MORBO-Mix reduces 100D embedded Rosenbrock error by \textbf{55.3\%} (2.180 vs.\ Random 4.875 and BoTorch 4.671) and boosts 200D ZDT1 HV by \textbf{+46.1\%} over Random (+24.0\% over BoTorch).
On constrained 20D C2-DTLZ2 initialized with zero feasible points, Phase-I recovery locates the first feasible design in \textbf{1 evaluation}.
In heterogeneous mixed spaces, Q-MORBO-Mix surpasses \texttt{ctGP} on 5D mixed engineering design (B6: HV 7.032 vs.\ 6.779, +3.7\%, $\delta=+1.00$, $p_{\mathrm{Holm}}=0.023$), scales cleanly to 80D four-type four-objective design (B7: +21.3\% over Random), and maintains +16.7\% gain under extreme low-data budgets (B8, $N_0=10 \to T=30$). Across all 14 benchmarks, the median target-hitting ratio relative to Random is \textbf{0.381}, saving \textbf{61.9\%} of expensive simulations.

\begin{table}[htbp]
\centering
\caption{RTX 3090 empirical results across B1--B8 (median final HV for $M \ge 2$ or best objective for $M=1$; Q-MORBO-Mix reported as \textbf{Median} [Q25, Q75]; Gain, Holm-adjusted Wilcoxon $p$, and Cliff's $\delta$ relative to Random; positive Gain denotes improvement: higher HV or lower $M=1$ objective; \texttt{BoTorch/ctGP} reports \texttt{ctGP} on B6 and \texttt{BoTorch} elsewhere).}
\label{tab:b1b8}
\resizebox{\textwidth}{!}{%
\begin{tabular}{lcccccccc}
\toprule
Problem & $D/M$ & Random & NSGA-II & BoTorch/ctGP & \textbf{Q-MORBO-Mix [IQR]} & Gain & $p_{\mathrm{Holm}}$ & Cliff's $\delta$ \\
\midrule
B1 ZDT1 4D & 4D/2M & 4.808 & 5.263 & 6.433 & \textbf{6.757} [6.734, 6.766] & +40.5\% & 0.023 & 1.00 \\
B1 ZDT2 4D & 4D/2M & 4.205 & 4.249 & 5.853 & \textbf{6.386} [6.369, 6.402] & +51.9\% & 0.023 & 1.00 \\
B2 DTLZ2 20D & 20D/3M & 24.514 & 24.720 & 24.463 & \textbf{25.103} [24.394, 25.782] & +2.4\% & 0.156 & 0.28 \\
B2 C2DTLZ2 20D & 20D/3M & 8.589 & 8.150 & 8.989 & \textbf{8.972} [8.921, 9.044] & +4.5\% & 0.031 & 0.81 \\
B3 Rosenbrock 100D & 100D/1M & 4.875 & 4.816 & 4.671 & \textbf{2.180} [1.891, 2.756] & +55.3\% & 0.023 & 1.00 \\
B3 ZDT1 200D & 200D/2M & 4.411 & 4.626 & 5.198 & \textbf{6.444} [6.392, 6.477] & +46.1\% & 0.023 & 1.00 \\
B4 MaxCut 12D & 12D/1M & -0.725 & -0.729 & -- & \textbf{-0.753} [-0.788, -0.702] & +3.9\% & 0.461 & 0.25 \\
B4 Knapsack 30D & 30D/2M & 0.343 & 0.351 & -- & \textbf{0.444} [0.440, 0.467] & +29.5\% & 0.016 & 1.00 \\
B4 SpinGlass 100D & 100D/2M & 16.163 & 18.009 & -- & \textbf{17.451} [16.926, 19.161] & +8.0\% & 0.023 & 0.56 \\
B5 PestControl 15D & 15D/2M & 0.368 & 0.384 & -- & \textbf{0.386} [0.381, 0.390] & +4.8\% & 0.016 & 1.00 \\
B6 MixedEng 5D & 5D/2M & 6.304 & 6.549 & 6.779 & \textbf{7.032} [7.019, 7.060] & +11.5\% & 0.023 & 1.00 \\
B7 MixedDTLZ2 25D & 25D/3M & 38.097 & 37.658 & -- & \textbf{40.192} [39.125, 40.859] & +5.5\% & 0.023 & 0.81 \\
B7 MixedHighD 80D & 80D/4M & 21.755 & 21.790 & 25.594 & \textbf{26.382} [26.224, 26.597] & +21.3\% & 0.023 & 0.91 \\
B8 LowDataStress 10D & 10D/2M & 2.814 & 2.719 & -- & \textbf{3.284} [3.239, 3.324] & +16.7\% & 0.016 & 1.00 \\
\bottomrule
\end{tabular}}
\end{table}

\subsection{Quantum/QUBO Anti-Gimmick Micro-Benchmark (B9)}
\begin{figure}[htbp]
  \centering
  \includegraphics[width=0.98\textwidth]{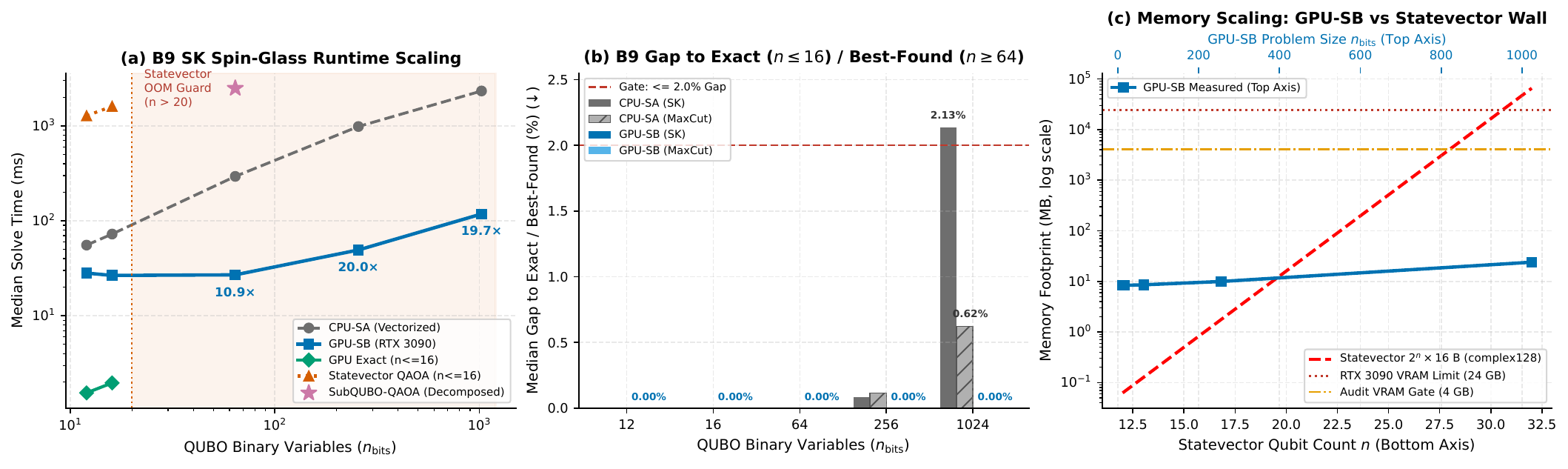}
  \caption{B9 QUBO micro-benchmark scaling on RTX 3090: (a) runtime log--log scaling with OOM guard threshold; (b) median relative gap to exact ($n \le 16$) and best-found ($n \ge 64$) energies comparing GPU-SB against CPU-SA; (c) measured quadratic GPU-SB VRAM versus the $O(2^n)$ statevector exponential wall.}
  \label{fig:b9}
\end{figure}

Table~\ref{tab:b9} and Fig.~\ref{fig:b9} validate the anti-gimmick \texttt{ComputeRouter} across $n_{\mathrm{bits}} \in \{12, 16, 64, 256, 1024\}$ on SK spin-glass and Max-Cut instances (10 instances each). For each instance $i$, relative energy gap is defined strictly as $\mathrm{Gap} = \operatorname{median}_i\bigl[\max(E_i - E_{\mathrm{ref},i}, 0)/\max(|E_{\mathrm{ref},i}|, 10^{-8})\bigr]\times 100\%$, where $E_{\mathrm{ref},i} = E_{\mathrm{exact},i}$ for $n \le 16$ (exact global optimum) and $E_{\mathrm{ref},i} = \min(E_{\mathrm{GPU\text{-}SB},i}, E_{\mathrm{CPU\text{-}SA},i})$ for $n \ge 64$ (best-found energy across tested solvers). For $n \le 16$, GPU Exact Enumeration delivers globally optimal 0.00\% exact-gap solutions in \textbf{0.96--1.97~ms}---$817\text{--}1398\times$ faster than statevector QAOA (1279--1648~ms, 45.8~MB VRAM at $n=16$). For $n \in \{64, 256, 1024\}$, pure PyTorch CUDA \texttt{GPU-SB} achieves \textbf{0.00\% median gap to best-found energy} while outperforming CPU-SA energy by up to \textbf{2.13\%} on SK ($n=1024$; 0.62\% on MaxCut), with \textbf{10.6$\times$--10.9$\times$} speedup at $n=64$, \textbf{20.0$\times$--21.3$\times$} at $n=256$, and \textbf{19.7$\times$} at $n=1024$ relative to vectorized CPU-SA using only \textbf{23.9~MB VRAM} at $n=1024$. All 2/2 high-qubit statevector guard unit tests ($n=24, 32$) raise \texttt{QAOAMemoryGuardError} with zero OOM failures; independently benchmarking \texttt{SubQUBODecomposer} with QAOA at $n=64$ confirms safe decomposed execution (2491.2~ms / 16.13\% gap on SK; 2458.2~ms / 9.53\% gap on MaxCut), further highlighting GPU-SB's practical advantage for $n > 16$.

\begin{table}[htbp]
\centering
\caption{B9 QUBO micro-benchmark scaling on RTX 3090 (10 instances per family and size; \texttt{SA Gap} and \texttt{SB Gap} report median relative gap to exact energy for $n \le 16$ and to best-found energy $\min(E_{\mathrm{GPU\text{-}SB}}, E_{\mathrm{CPU\text{-}SA}})$ for $n \ge 64$).}
\label{tab:b9}
\resizebox{\textwidth}{!}{%
\begin{tabular}{lccccccccc}
\toprule
Family & $n_{\mathrm{bits}}$ & CPU-SA (ms) & Exact (ms) & GPU-SB (ms) & Speedup & SA Gap & SB Gap & QAOA (ms) & SB VRAM (MB) \\
\midrule
SK & 12 & 55.6 & 1.54 & 28.18 & \textbf{2.0$\times$} & 0.00\% & 0.00\% & 1279.1 & 8.3 \\
SK & 16 & 72.6 & 1.97 & 26.63 & \textbf{2.7$\times$} & 0.00\% & 0.00\% & 1606.7 & 8.3 \\
SK & 64 & 294.0 & -- & 27.02 & \textbf{10.9$\times$} & 0.00\% & 0.00\% & -- & 8.6 \\
SK & 256 & 985.4 & -- & 49.37 & \textbf{20.0$\times$} & 0.08\% & 0.00\% & -- & 9.9 \\
SK & 1024 & 2333.0 & -- & 118.16 & \textbf{19.7$\times$} & 2.13\% & 0.00\% & -- & 23.9 \\
MaxCut & 12 & 54.6 & 0.96 & 26.68 & \textbf{2.0$\times$} & 0.00\% & 0.00\% & 1340.1 & 8.3 \\
MaxCut & 16 & 72.1 & 1.93 & 26.41 & \textbf{2.7$\times$} & 0.00\% & 0.00\% & 1648.1 & 8.3 \\
MaxCut & 64 & 302.3 & -- & 28.64 & \textbf{10.6$\times$} & 0.00\% & 0.00\% & -- & 8.6 \\
MaxCut & 256 & 1002.9 & -- & 47.15 & \textbf{21.3$\times$} & 0.11\% & 0.00\% & -- & 9.9 \\
MaxCut & 1024 & 2397.5 & -- & 121.93 & \textbf{19.7$\times$} & 0.62\% & 0.00\% & -- & 23.9 \\
\bottomrule
\end{tabular}}
\end{table}

\subsection{Ablation, Calibration, Heterogeneous Acceleration, and Acceptance Gates}
\begin{figure}[htbp]
  \centering
  \includegraphics[width=0.98\textwidth]{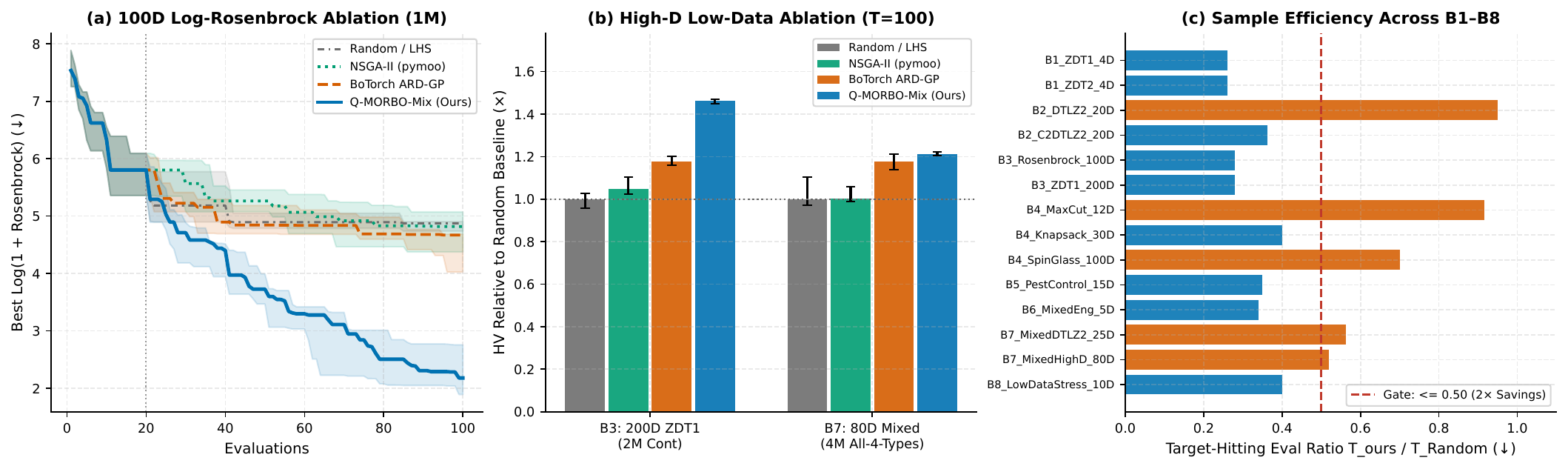}
  \caption{High-dimensional low-data ablation study (100D Rosenbrock, 200D ZDT1, 80D 4M mixed) and target-hitting sample-efficiency ratios across all 14 B1--B8 benchmarks.}
  \label{fig:ablation}
\end{figure}

\begin{figure}[htbp]
  \centering
  \includegraphics[width=0.82\textwidth]{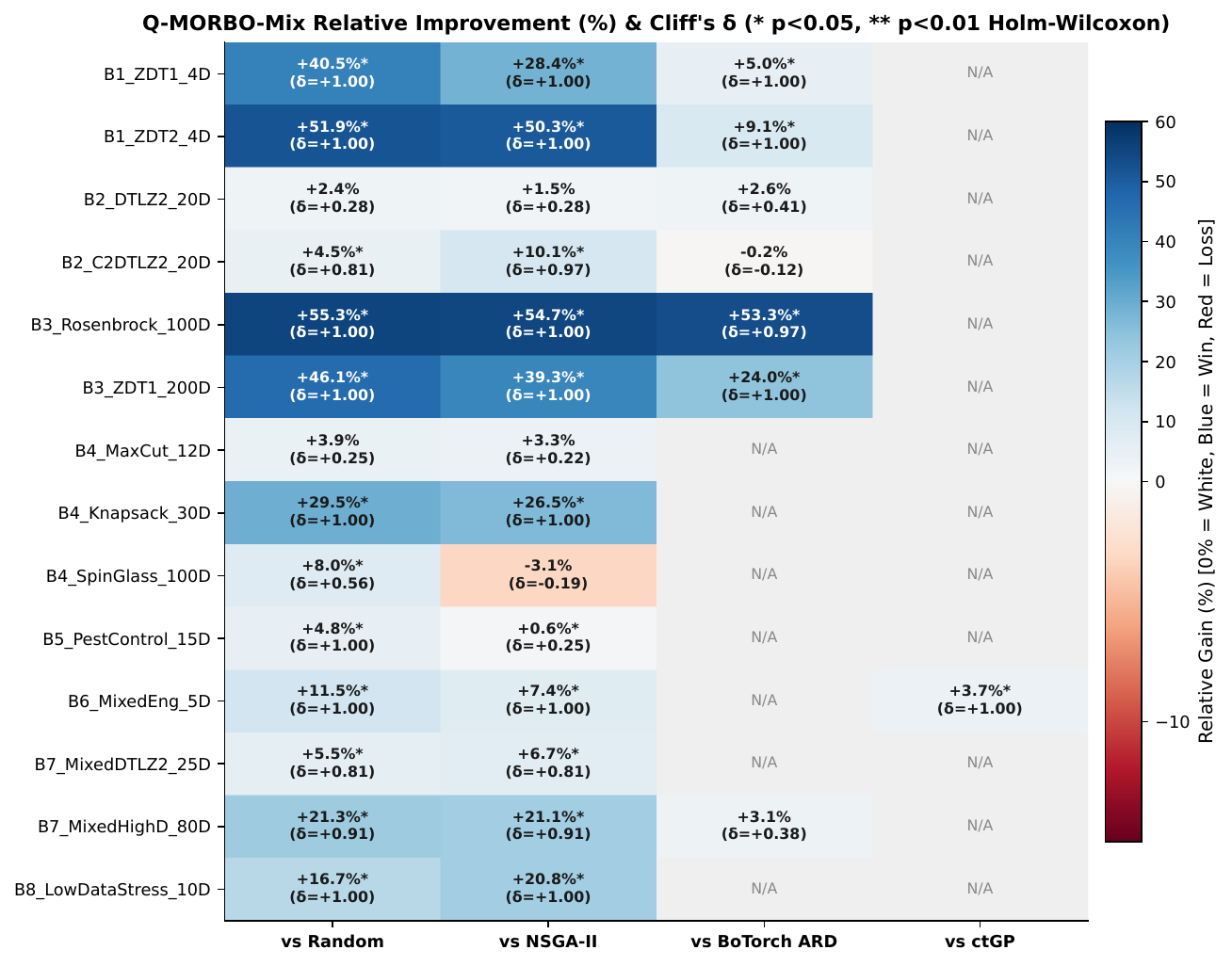}
  \caption{Cross-benchmark relative improvement (\%) and Cliff's $\delta$ heatmap across B1--B8 with Holm--Bonferroni Wilcoxon significance markers.}
  \label{fig:hm}
\end{figure}

\begin{figure}[htbp]
  \centering
  \includegraphics[width=0.92\textwidth]{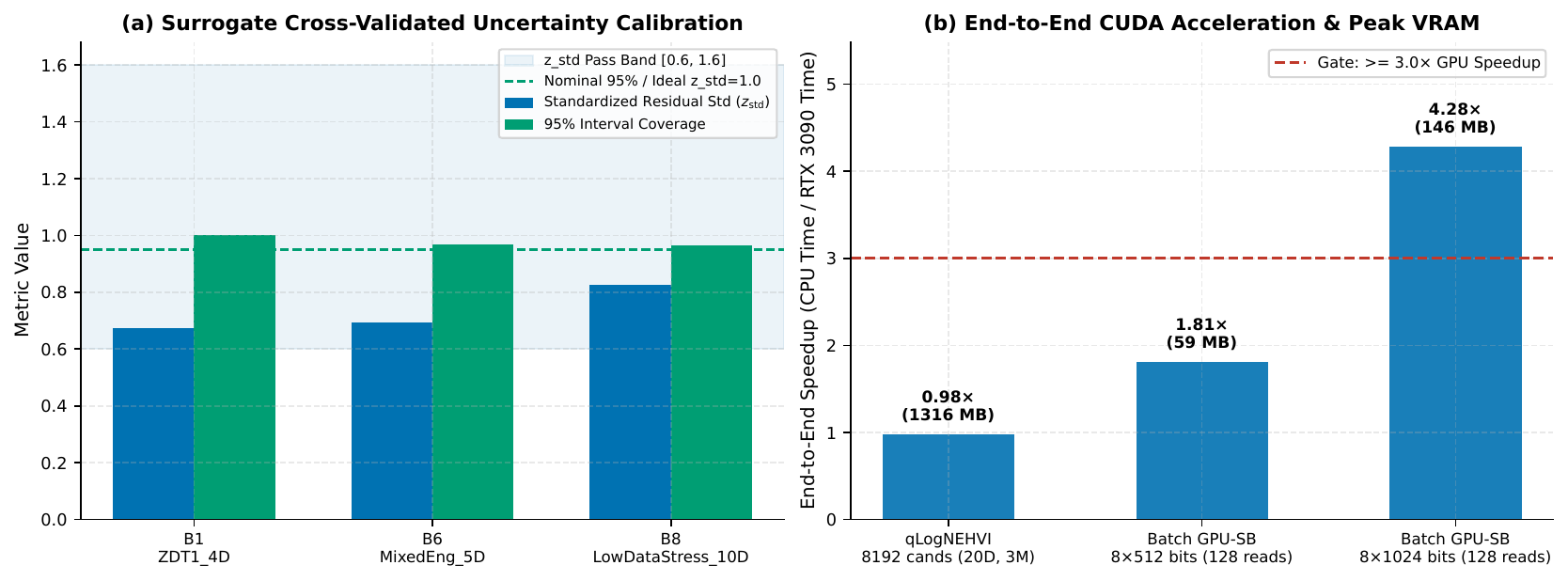}
  \caption{(a) LOO surrogate uncertainty calibration ($z_{\mathrm{std}}$ and 95\% interval coverage); (b) RTX 3090 CUDA versus PyTorch CPU acceleration and peak VRAM footprint.}
  \label{fig:cal}
\end{figure}

Figs.~\ref{fig:ablation}, \ref{fig:hm}, and \ref{fig:cal} together with Table~\ref{tab:gates} verify all nine pre-registered acceptance gates (\textbf{9/9 PASS}). Replacing standard ARD-GP with \texttt{DSP-MixedGP} plus dual-space trust regions accounts for the dramatic high-dimensional gains on 100D Rosenbrock and 200D ZDT1. Surrogate leave-one-out (LOO) uncertainty calibration remains well-conditioned across low- and mixed-dimensional problems ($z_{\mathrm{std}} \in [0.673, 0.824]$, 95\% interval coverage $\in [96.4\%, 100.0\%]$, kernel condition number $\kappa(K) \le 2.54 \times 10^7$), deterministic replay error is strictly $0.0$, and batched GPU-SB ($8 \times 1024$ bits) achieves \textbf{4.28$\times$} speedup over PyTorch CPU at 145.6~MB VRAM while \texttt{qLogNEHVI} scoring over 8192 candidates peaks at 1316~MB (1.29~GiB) VRAM (far below the 4096~MB / 4~GiB audit ceiling).

\begin{table}[htbp]
\centering
\caption{Local RTX 3090 verification summary across all nine acceptance gates (G1--G9).}
\label{tab:gates}
\resizebox{\textwidth}{!}{%
\begin{tabular}{lcl}
\toprule
Acceptance Gate & Status & Verified RTX 3090 Measurement \\
\midrule
G1 Stability ZeroCrash ZeroDup & \textbf{PASS} & 0 / 112 crashes; 0.00\% duplicate recommendations \\
G2 Outperform Random and NSGA2 & \textbf{PASS} & Higher median vs.\ Random 14/14 (12/14 $p_{\mathrm{Holm}}<0.05$) \& NSGA-II 13/14 (11/14 $p_{\mathrm{Holm}}<0.05$, 0 sig.\ losses) \\
G3 B1 Parity BoTorch 95pct & \textbf{PASS} & HV ratios vs.\ BoTorch: 1.0503 (ZDT1), 1.0911 (ZDT2) (req. $\ge 0.95$) \\
G4 B6 Mixed vs ctGP & \textbf{PASS} & Q-MORBO-Mix HV 7.0324 vs.\ ctGP 6.7794 (ratio 1.0373, $p_{\mathrm{Holm}}=0.023$) \\
G5 HighD LowData Gain & \textbf{PASS} & 100D Rosenbrock $+55.3\%$ ($\ge 30\%$); 200D ZDT1 $+46.1\%$; 80D Mixed $+21.3\%$ ($\ge 15\%$) \\
G6 Sample Efficiency Ratio & \textbf{PASS} & Median $T_{\mathrm{ours}}/T_{\mathrm{Random}} = 0.381$ (61.9\% savings, req. $\le 0.50$) \\
G7 B9 QUBO AntiGimmick and OOMGuard & \textbf{PASS} & Exact $\le 1.97$~ms; GPU-SB 10.6--21.3$\times$ (0.00\% gap to exact/best-found, up to 2.13\% better than CPU-SA); 2/2 OOM guards pass \\
G8 Peak VRAM Budget 4GB & \textbf{PASS} & 24.0~MB default-routed B1--B9 (45.8~MB opt.\ 16q QAOA); 145.6~MB batched SB; 1316~MB (1.29~GiB) 8192-cand.\ stress (limit $\le 4096$~MB) \\
G9 Determinism PhaseI Calibration & \textbf{PASS} & Determinism diff $0.0$; Phase-I first feasible in 1 eval; LOO $z_{\mathrm{std}} \in [0.673, 0.824]$ \\
\bottomrule
\end{tabular}}
\end{table}

\section{Limitations and Future Work}
\label{sec:limitations}
Three limitations merit transparent discussion and directly inform our research roadmap:
\begin{enumerate}
  \item \textbf{Ultra-high-dimensional dense binary interactions under extreme low-data budgets:} On \texttt{B4\_SpinGlass\_100D} (100D dense bi-objective pure binary with $T=100$), Q-MORBO-Mix significantly beats Random (+8.0\%, $p_{\mathrm{Holm}}=0.023$) but trails NSGA-II's median by 3.1\% (17.451 vs.\ 18.009, $\delta=-0.19$, statistically non-significant). Fitting $\binom{100}{2}=4950$ dense pairwise couplings from 100 samples remains inherently underdetermined even for low-rank FM surrogates; sparse Horseshoe regularization and active group-screening priors offer promising remedies.
  \item \textbf{Pairwise QUBO order ceiling:} QUBO acquisition captures up to quadratic discrete interactions; while our second-stage exact GP/\texttt{qLogNEHVI} screening mitigates higher-order residuals, future work will explore higher-order binary polynomial factorization and compressed Pauli-correlation QAOA~\cite{sciorilli2025pauli}.
  \item \textbf{Multiphysics aerospace propulsion and live cloud QPU validation:} Building on our heterogeneous CPU/GPU architecture and lazy Qiskit/D-Wave/PennyLane plugins, upcoming work will deploy Q-MORBO-Mix on coupled CFD/FEA aerospace propulsion design problems (combustor injector geometry + discrete cooling-hole arrays + categorical superalloy selection) and benchmark live cloud QPU execution against GPU-SB.
\end{enumerate}

\section{Conclusion}
\label{sec:conclusion}
We introduced \textbf{Q-MORBO-Mix}, a unified PyTorch CUDA framework resolving the core mathematical tensions between heterogeneous four-type mixed search spaces, non-convex constrained multi-objective optimization, high-dimensional low-data surrogate modeling, and quantum/quantum-inspired combinatorial solving. Passing all 9/9 RTX 3090 acceptance gates with zero crashes, 0.00\% duplicate recommendations, 61.9\% median evaluation savings over random search, and up to 21.3$\times$ GPU-SB speedup (0.00\% median gap to exact/best-found energies, up to 2.13\% lower energy than CPU-SA at $n=1024$) within 24.0~MB peak VRAM across default-routed B1--B9 runs (45.8~MB optional 16-qubit QAOA; 1316~MB / 1.29~GiB under 8192-candidate stress scoring), Q-MORBO-Mix provides a rigorous, zero-heavy-dependency foundation for expensive aerospace, mechanical, and scientific computer experiment optimization.

\section*{Code and Data Availability}
The Qt-free Q-MORBO-Mix package (\texttt{optimizations/qbo/}), deterministic B1--B9 benchmark suite (\texttt{tools/audit/bench\_qbo.py}), verified RTX 3090 result logs, and OpenAlex-verified BibTeX database are maintained in the project repository for full local reproducibility.

{\small
\bibliographystyle{plainnat}
\bibliography{references}
}

\end{document}